\pdfoutput=1
\documentclass[letterpaper]{article} % DO NOT CHANGE THIS
\usepackage{aaai2027}
\usepackage[hyphens]{url}  % DO NOT CHANGE THIS
\usepackage{graphicx} % DO NOT CHANGE THIS
\usepackage{natbib}  % DO NOT CHANGE THIS AND DO NOT ADD ANY OPTIONS TO IT
\usepackage{caption} % DO NOT CHANGE THIS AND DO NOT ADD ANY OPTIONS TO IT
\usepackage{booktabs}
\usepackage{multirow}
\usepackage{array}
\usepackage{colortbl}
\usepackage{amsmath}
\usepackage{amssymb}
\usepackage{amsthm}
\usepackage{xcolor}
\usepackage{inconsolata}
\newcommand{\method}{FDR-TAFM-DUCT}

\newcommand{\avgacc}{Avg-ACC}
\newcommand{\imagenetr}{ImageNet-R}
\newcommand{\domainnet}{DomainNet}
\newcommand{\takeaway}[1]{\paragraph{Takeaway.} #1}

\definecolor{averagecolor}{HTML}{E5F4F0}

\newtheorem{proposition}{Proposition}

\title{Multi-Level Drift Consolidation for Prompt-Based Domain-Incremental Recognition}
\author{
    Yu Ji\textsuperscript{\rm 1}\equalcontrib,
    Ruihan Liu\textsuperscript{\rm 1}\equalcontrib,
    Xueyi Zhang\textsuperscript{\rm 2},
    Siqi Cai\textsuperscript{\rm 3},\\
    Hongli Chang\textsuperscript{\rm 4},
    Jinlin Guo\textsuperscript{\rm 5},
    Jinping Sui\textsuperscript{\rm 6},
    Jincai Huang\textsuperscript{\rm 5}
}
\affiliations{
    \textsuperscript{\rm 1}Fudan University\\
    \textsuperscript{\rm 2}National University of Singapore\\
    \textsuperscript{\rm 3}School of Intelligence Science and Engineering, Harbin Institute of Technology\\
    \textsuperscript{\rm 4}Shandong Institute of Brain Science and Brain-inspired Research, Shandong First Medical University \& Shandong Academy of Medical Sciences\\
    \textsuperscript{\rm 5}National University of Defense Technology\\
    \textsuperscript{\rm 6}Dalian Naval Academy
}

\begin{document}
\maketitle

\begin{abstract}
Domain-incremental recognition requires a model to adapt to a sequence of visually shifted domains while retaining previously acquired knowledge, without access to domain identities at test time. Although prompt-based learners provide a compact means of storing reusable domain knowledge, errors can propagate throughout the prediction pipeline: prompt retrieval may be visually mismatched to the input, the resulting representation may retain residual domain bias, and the classifier may drift away from previously learned decision geometry. We identify this coupled failure as cascaded drift and propose a multi-level drift consolidation framework with three stage-specific components. First, Feature-Domain-Routed Prompting (FDR-Prompt) combines prompt-key compatibility with frozen feature-domain memory to construct sample-adaptive mixtures of historical prompts. Second, Task-Adaptive Feature Modulation (TAFM) learns a bounded residual correction for each prompt-conditioned feature, reducing remaining domain bias before classification. Third, Dual-Anchor Unified Classifier Tuning (DUCT) aligns classifier directions with both historical classifier anchors and accumulated class prototypes. A stage-wise risk decomposition connects the three components to prompt-routing error, representation mismatch, and classifier drift. On ImageNet-R, the complete framework improves final average accuracy from $70.75{\pm}0.22$ to $75.13{\pm}0.09$ while reducing forgetting; experiments on DomainNet, ImageNet-C, and ImageNet-Mix provide additional cross-dataset evidence for the proposed framework.These results demonstrate that reusable prompt knowledge is most effective when prompt selection, representation formation, and classifier geometry are consolidated jointly.
\end{abstract}

\section{Introduction}

Domain-incremental learning (DIL) learns from a non-stationary stream in which the label space remains fixed but the visual distribution changes across sessions \citep{delange2022continual}. The same classes may successively appear as photographs, sketches, cartoons, paintings, or other renditions. After the final session, the learner must recognize all observed domains without access to the test-domain identity. Its central challenge is therefore twofold: acquiring the current domain and preserving knowledge that remains useful under future domain shifts.

Replay and parameter regularization can alleviate forgetting, but replay retains historical samples and strong regularization can restrict adaptation to a substantially shifted domain \citep{li2017lwf,kirkpatrick2017ewc,rebuffi2017icarl,dohare2024loss,zhou2024continual}. Prompt-based continual learning offers a parameter-efficient alternative: a large pre-trained backbone remains frozen while compact prompts store domain-specific adaptation knowledge \citep{jia2022vpt,wang2022l2p,wang2022dualprompt,smith2023coda}. Historical prompts can also be composed at inference to reuse knowledge shared across domains.

\begin{figure}[t]
\centering
\includegraphics[width=1\columnwidth]
{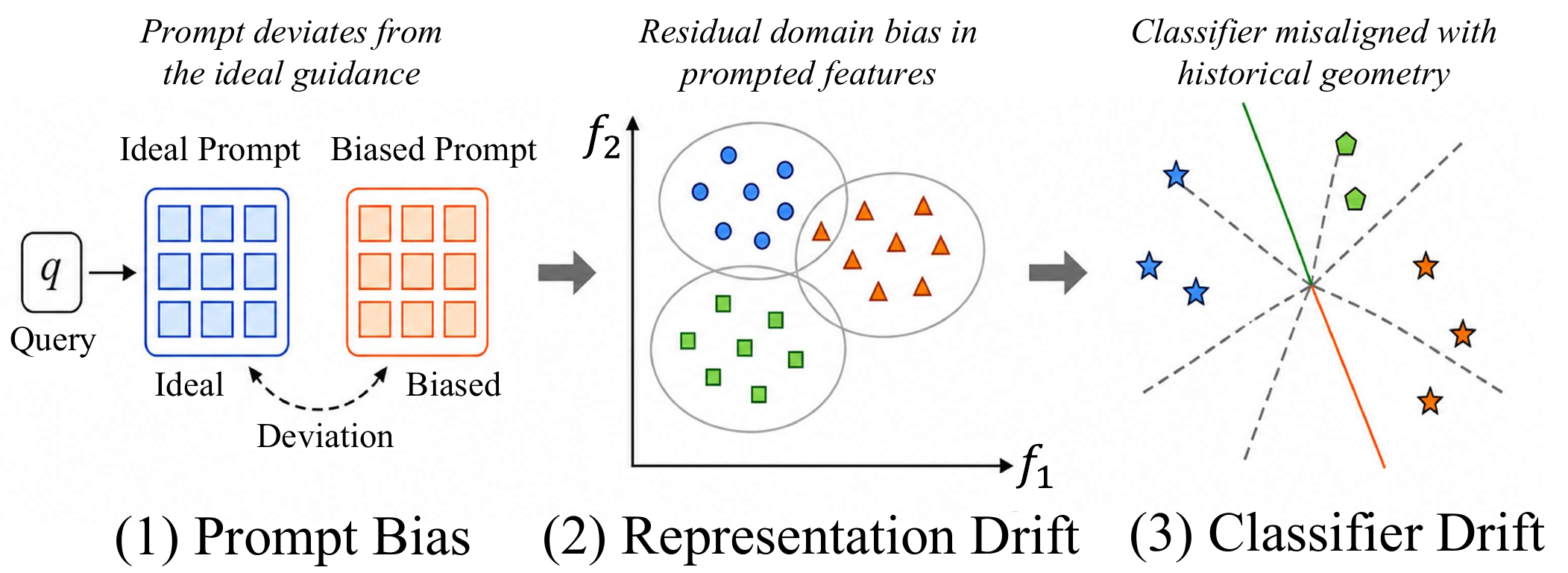}
\caption{Motivation of the FDR-TAFM-DUCT framework. In prompt-based domain-incremental learning, adaptation errors can cascade from prompt retrieval to prompted representations and finally to classifier geometry, motivating stage-wise consolidation across the prompt, feature, and classifier levels.}
\label{fig:cascaded_drift}
\end{figure}

Existing prompt-based learners make compact prompt knowledge reusable through learned keys, prompt composition, and cross-domain reuse \citep{wang2022l2p,smith2023coda,xu2025kaprompt,wang2024comprehensive,liang2024inflora,mcdonnell2023ranpac,yu2024boosting,zhang2023slca,goswami2023fecam,wang2023hierarchical}. However, compatible prompts may still be visually mismatched, leaving residual style bias in the feature and misaligning classifier weights. Thus, retrieval errors can propagate through the representation and amplify at the decision boundary, forming the cascaded drift shown in Figure~\ref{fig:cascaded_drift}.

To address this limitation, we propose \method{}, which consolidates the complete prompt-to-prediction path. FDR-Prompt augments prompt-key compatibility with a visual-domain prior derived from frozen feature-domain centers. Rather than assigning each test image to a single domain, it uses the combined evidence to construct a sample-adaptive soft mixture of historical prompts without requiring a test-time domain label. TAFM subsequently learns a lightweight residual correction from the prompt-conditioned feature, reducing domain-dependent feature mismatch before classification. DUCT finally stabilizes classifier geometry by jointly constraining classifier directions with historical classifier anchors and accumulated visual class prototypes.The three components operate sequentially and share only compact statistics; no historical image is replayed.

% To address this limitation, we propose \method{}, which consolidates the complete prompt-to-prediction path. FDR first stores one center for each observed domain in the frozen feature space. For every test image, similarities to these centers provide a visual-domain prior that complements prompt-key similarity and guides soft prompt composition. TAFM subsequently applies a trainable convolutional modulation to the prompt-conditioned feature, correcting domain-dependent residuals before classification. DUCT finally regularizes the classifier toward historical classifier anchors and visual class prototypes. The three modules operate in sequence and share only compact statistics; no historical image is replayed.

The design is supported by a stage-wise risk decomposition. By inserting intermediate predictors that differ only in routing, representation, or classifier state, the excess risk can be separated into three corresponding discrepancy terms. This analysis does not assume that one stage dominates every dataset. Instead, it explains why prompt-only alignment can leave unresolved error and motivates the matched ablations used in our experiments.

\paragraph{Contributions.}
\begin{itemize}
  \item \textbf{Problem identification.} We identify cascaded drift in prompt-based DIL: prompt reuse, prompt-conditioned representations, and classifier geometry can become mutually inconsistent under sequential domain shifts.
  \item \textbf{Methodological contribution.} We introduce a unified three-stage framework consisting of FDR-Prompt for feature-guided reusable prompt mining, TAFM for prompt-conditioned representation refinement, and DUCT for classifier-geometry consolidation.
  % \item \textbf{Methodological contribution.} We introduce a unified three-stage framework in which FDR performs feature-domain guided prompt composition, TAFM corrects residual representation mismatch, and DUCT consolidates the final decision geometry.
  \item \textbf{Experimental validation.} Experiments across four domain-incremental benchmarks, together with stage-matched ablations, forgetting analysis, and mechanism diagnostics, show a $4.38$-point gain over the matched prompt baseline on \imagenetr{} and provide cross-dataset evidence for the proposed framework.
\end{itemize}

\section{Related Work}

\subsection{Prompt-Based Continual Learning}

\begin{figure}[!htbp]
\centering
\includegraphics[width=0.98\columnwidth]{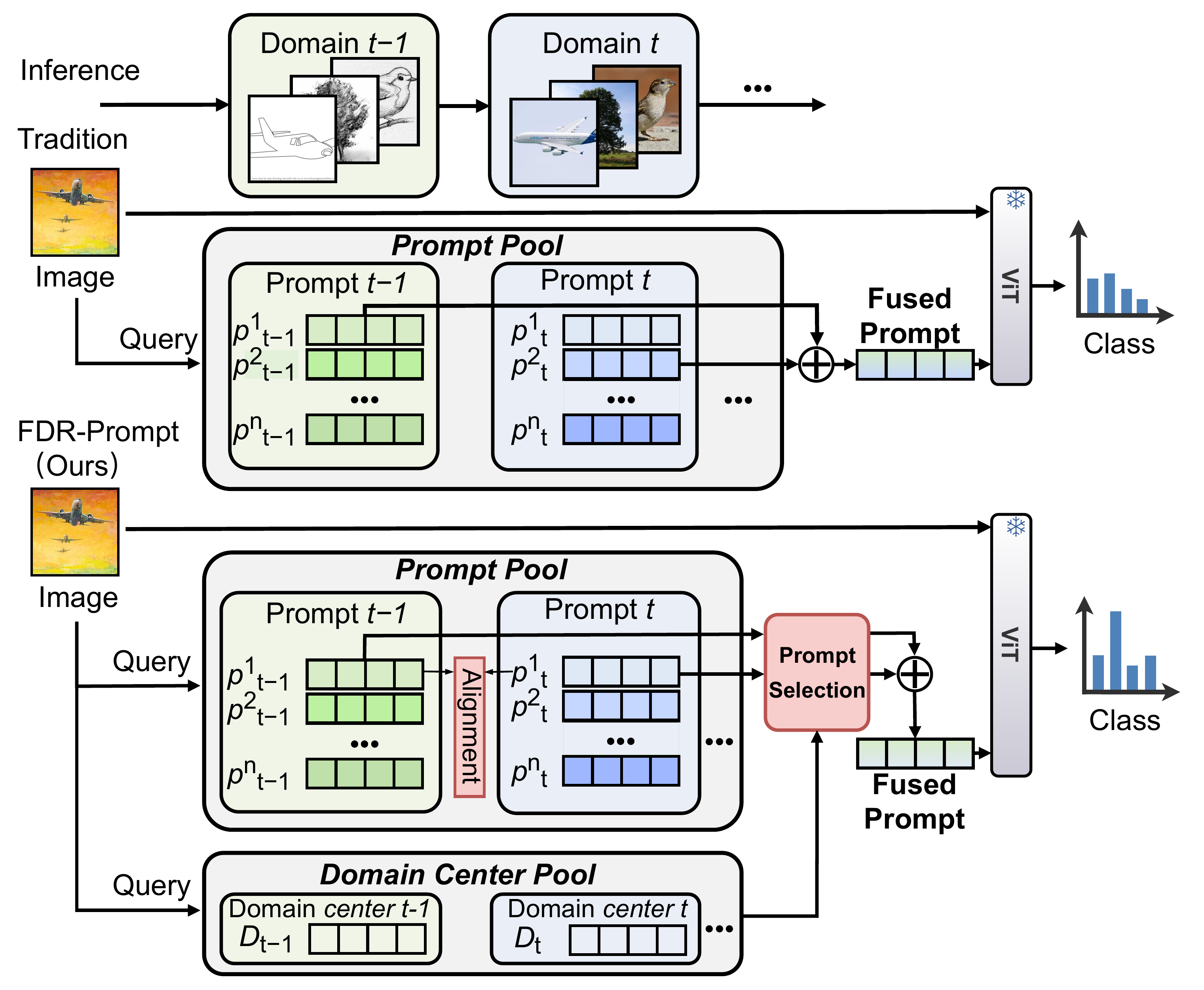}\hfill
\caption{Conceptual comparison with prompt-only DIL methods.}
\label{fig:method_comparison}
\end{figure}

Visual prompt tuning adapts frozen vision transformers with trainable prompt tokens \citep{jia2022vpt}. Query-key retrieval, prompt decomposition, and soft prompt composition make domain-specific knowledge reusable across sequential domains \citep{wang2022l2p,wang2022dualprompt,smith2023coda,wang2022sprompts,liu2024compositional,xu2025componential,gao2024consistent}. However, existing prompt-mining mechanisms mainly focus on selecting or composing prompt knowledge. Our work extends prompt mining into a feature-guided process in which prompt compatibility and visual-domain evidence are jointly used to determine sample-specific prompt mixtures. We then study how the resulting prompt-conditioned feature and classifier geometry should be consolidated after prompt selection. Figure~\ref{fig:method_comparison} summarizes this distinction.

% Visual prompt tuning adapts frozen vision transformers with trainable prompt tokens \citep{jia2022vpt}. L2P retrieves prompts by query-key matching \citep{wang2022l2p}, DualPrompt separates general and expert prompts \citep{wang2022dualprompt}, and CODA-Prompt decomposes prompts into attention-weighted components \citep{smith2023coda}. For DIL, S-Prompts shows that a pre-trained transformer can be a strong learner when domain prompts are selected appropriately \citep{wang2022sprompts}, and recent work studies componential prompt-knowledge alignment across domains \citep{xu2025kaprompt}. This line establishes prompt compatibility as a core DIL objective; our work asks whether compatible prompts also yield stable representations and decision boundaries after sequential domain learning.
% Figure~\ref{fig:method_comparison} summarizes this distinction.

\subsection{Domain-Incremental Learning}

% In DIL, domains arrive sequentially while the label space remains fixed, unlike class-incremental learning where the classifier expands over time. Classical methods regularize parameter updates or preserve exemplar-based classifiers \citep{li2017lwf,kirkpatrick2017ewc,rebuffi2017icarl}. With frozen foundation backbones, DIL can instead be viewed as adaptation and routing over compact modules: the model must retain old-domain competence while choosing an appropriate adaptation path for each test image.% 

In DIL, domains arrive sequentially while the label space remains fixed, so the learner must handle distribution shift rather than new-class acquisition, often without an explicit domain identifier at test time. Classical continual-learning methods address forgetting through output distillation, parameter regularization, or exemplar-based representations \citep{li2017lwf,kirkpatrick2017ewc,rebuffi2017icarl}, but do not directly specify how a replay-free prompt learner should combine domain-specific knowledge at inference. Recent transformer-based DIL methods therefore use compact prompt modules with a frozen backbone, from domain-specific prompts to compositional, componential, and consistent prompt reuse \citep{wang2022sprompts,liu2024compositional,xu2025componential,gao2024consistent}. These methods mainly focus on retaining or selecting prompt knowledge; our work further treats DIL as a prompt-to-prediction pipeline, where the retrieved prompt mixture, prompt-conditioned feature, and classifier geometry all need consolidation.

\section{The Proposed Method}

We formulate DIL, diagnose cascaded drift across prompt retrieval, representation formation, and classification, and then present the three corresponding consolidation mechanisms.

\begin{figure*}[!t]
\centering
\includegraphics[width=0.98\textwidth]{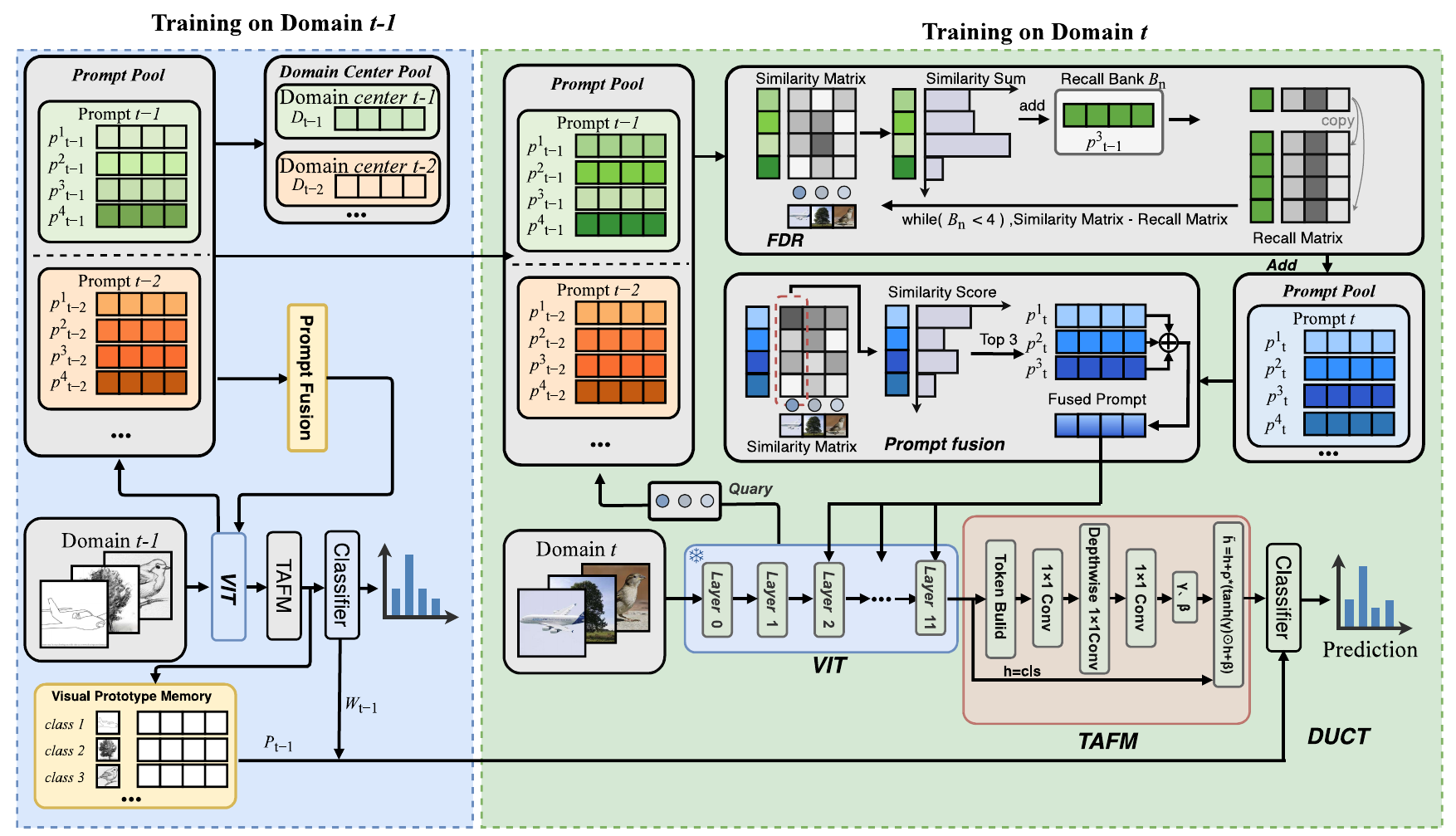}
\caption{Complete training and inference pipeline of \method{}: FDR-Prompt routes reusable prompts, TAFM corrects prompt-conditioned features, and DUCT consolidates the classifier using historical anchors and class prototypes without storing raw images.}
% \caption{Complete training and inference pipeline of \method{} over a domain stream. (a) FDR-Prompt performs feature-guided reusable prompt mining by combining prompt-key compatibility with frozen feature-domain similarity to produce sample-specific Top-$K$ prompt weights. (b) The fused prompt conditions the frozen backbone, TAFM corrects the resulting feature, and DUCT constrains the classifier with historical classifier and class-prototype anchors. At the end of each domain, only compact centers, prototypes, and classifier anchors are updated; no raw image is retained.}
% \caption{Complete training and inference pipeline of \method{} over a domain stream. (a) FDR combines prompt-key and frozen domain-center similarities to produce sample-specific Top-$K$ prompt weights. (b) The fused prompt conditions the frozen backbone, TAFM corrects the resulting feature, and DUCT constrains the classifier with historical classifier and class-prototype anchors. At the end of each domain, only compact centers, prototypes, and classifier anchors are updated; no raw image is retained.}
\label{fig:overview}
\end{figure*}

\subsection{Preliminaries}

We observe domains $\mathcal{D}_1,\ldots,\mathcal{D}_T$ with a shared label space $\mathcal{Y}$ but changing image distributions. At session $t$, the learner uses data from $\mathcal{D}_t$ and compact statistics from previous sessions, but not raw previous-domain images. After the final session, evaluation covers all domains without test-time domain labels.

Let $f_\theta$ be a frozen visual backbone, $P_t$ be the prompt parameters learned up to session $t$, and $g_W$ be the classifier with weights $W$. The prediction for a test image $x$ is
\begin{equation}
  \hat y = \arg\max_y g_W(h(x;P_{1:t}))_y,
\end{equation}
where $h(x;P_{1:t})$ denotes the prompt-conditioned feature. The challenge is that $P_{1:t}$ contains multiple domain-specific adaptation components, and the test domain identity is unknown.

We report final average accuracy:
\begin{equation}
  \mathrm{\avgacc} = \frac{1}{T}\sum_{t=1}^{T}\mathrm{Acc}(\mathcal{D}_t).
\end{equation}
This metric emphasizes final retention over all domains. We also report mean and standard deviation over three seeds whenever an experiment is used to support a main claim.

\subsection{Motivational Study: Cascaded Drift}
\label{sec:theory}

Prompt retrieval is only the first transformation in a prompt-based DIL predictor. The retrieved prompt determines a prompt-conditioned representation, and that representation is interpreted by a classifier updated on a non-stationary domain stream. Prompt error, representation error, and classifier error therefore need not vary together. The following decomposition formalizes this observation.

Let $a^\star(x)$ be an ideal domain-mixture vector for image $x$, and let $a(x)$ be the routing weights produced by a method. Let $P(a)=\sum_i a_iP_i$ be the fused prompt, $m_\phi$ be a feature modulation function, and $W$ be the classifier. Assume the loss $\ell$ is $L_P$-Lipschitz with respect to the fused prompt representation, $L_H$-Lipschitz with respect to the feature, and $L_W$-Lipschitz with respect to classifier weights under normalized features.

\begin{proposition}[Informal multi-level excess-risk decomposition]
For a test distribution $\mathcal{D}$, the risk gap between a learned prompt system and an ideal consolidated system can be bounded as
\begin{align}
  R(\hat f)-R(f^\star)
  \leq&
  C_P\,\mathbb{E}_{x\sim\mathcal{D}}\|a(x)-a^\star(x)\|_1 \nonumber\\
  &+ C_H\,\mathbb{E}_{x\sim\mathcal{D}}\|m_\phi(h_x)-h_x^\star\|_2 \nonumber\\
  &+ C_W\,\|W-W^\star\|_F + \epsilon,
\end{align}
where the first term is routing error, the second is prompt-conditioned feature mismatch, the third is classifier drift, and $\epsilon$ collects approximation and optimization residuals.
\end{proposition}

\paragraph{Proof sketch.}
Replacing the router, feature map, and classifier one at a time and applying Lipschitz continuity yields the three terms; the constants absorb prompt, feature, and classifier norms.

The bound exposes three intervention points. If routing is accurate but prompt-conditioned features remain style-biased, the second term can dominate; if feature geometry is preserved but decision directions rotate, the third term remains. \method{} follows this decomposition:
% \begin{itemize}
%   \item FDR targets $\|a(x)-a^\star(x)\|_1$ through feature-domain routing.
%   \item TAFM targets $\|m_\phi(h_x)-h_x^\star\|_2$ through feature modulation.
%   \item DUCT targets $\|W-W^\star\|_F$ through classifier anchoring.
% \end{itemize}
% \begin{itemize}
%   \item FDR-Prompt addresses prompt-stage drift by injecting feature-domain evidence into prompt retrieval.
%   \item TAFM addresses representation-stage drift by modulating the prompt-conditioned feature before the classifier.
%   \item DUCT addresses classifier-stage drift by anchoring the current classifier to historical classifier and prototype states.
% \end{itemize}
\begin{itemize}
  \item FDR-Prompt targets $\|a(x)-a^\star(x)\|_1$ through feature-guided prompt mining.
  \item TAFM targets $\|m_\phi(h_x)-h_x^\star\|_2$ through feature modulation.
  \item DUCT targets $\|W-W^\star\|_F$ through classifier anchoring.
\end{itemize}

\subsection{The \method{} Approach}

\subsubsection{Overview}

As shown in Figure~\ref{fig:overview}, the frozen backbone receives sample-adaptive prompt mixtures from FDR-Prompt, TAFM refines the resulting feature, and DUCT consolidates the classifier with historical anchors and class prototypes. Across domains, the model stores only compact prompt, domain, prototype, and classifier statistics.

\begin{figure}[!htbp]
\centering
\includegraphics[width=0.98\columnwidth]{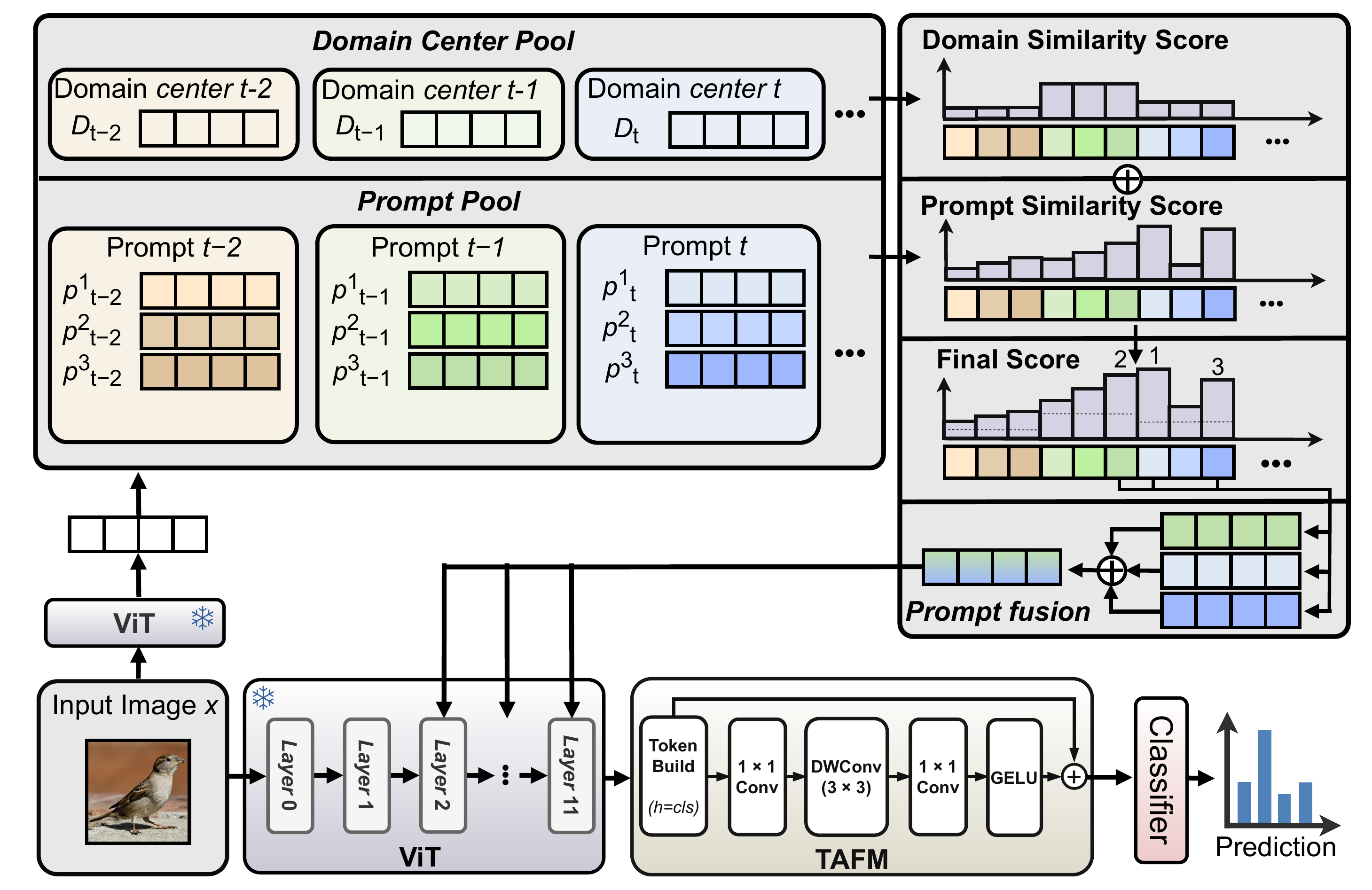}\hfill
\caption{Inference-time statistics reuse in the domain stream.}
\label{fig:inference_timeline}
\end{figure}

At inference, the model does not receive the domain identity. It first computes a sample-specific routing score from prompt-key compatibility and stored feature-domain centers, then uses the resulting weights to compose prompts. The prompted feature is modulated by TAFM and passed to the classifier, whose geometry has been consolidated during training by DUCT.

The complete training and inference pseudocode is provided in the appendix.

\subsubsection{FDR-Prompt: Feature-Domain-Routed Prompting}

FDR-Prompt is the first component of \method{} and performs reusable
prompt mining in a frozen visual feature space. It maintains a prompt
pool
\begin{equation}
  \mathcal{P}=\{(k_m,P_m)\}_{m=1}^{M},
\end{equation}
where $k_m\in\mathbb{R}^{d}$ is a learnable prompt key and
$P_m\in\mathbb{R}^{L_p\times d}$ is the corresponding prompt-token
block. The prompt pool stores compact domain-specific adaptation
knowledge that can be reused across later domains.

For an image $x$, the frozen backbone produces a retrieval query
$q(x)$ from the specified token or the mean patch-token feature. The
key-compatibility score for prompt $m$ is
\begin{equation}
  s_m^{\mathrm{key}}(x)
  =
  \left\langle
  \frac{q(x)}{\|q(x)\|_2},
  \frac{k_m}{\|k_m\|_2}
  \right\rangle .
\end{equation}

Prompt-key compatibility alone may not fully reflect the visual domain
of the input. FDR-Prompt therefore maintains a compact feature-domain
memory. After domain $t$, it stores a normalized domain center
\begin{equation}
  c_t =
  \frac{1}{|\mathcal{D}_t|}
  \sum_{(x,y)\in\mathcal{D}_t}
  \frac{q(x)}{\|q(x)\|_2}.
\end{equation}
The centers are accumulated through per-domain feature sums and counts
and are saved after each session. At inference, the normalized query is
compared with all observed domain centers:
\begin{equation}
  r_i(x)=
  \left\langle
  \frac{q(x)}{\|q(x)\|_2},
  \frac{c_i}{\|c_i\|_2}
  \right\rangle .
\end{equation}

Each prompt is associated with the domain in which it was created.
Let $d(m)$ denote the domain associated with prompt $m$. The
feature-domain score is converted into a prompt-level prior:
\begin{equation}
  s_m^{\mathrm{dom}}(x)=r_{d(m)}(x).
\end{equation}

FDR-Prompt combines key compatibility and feature-domain evidence into
a unified prompt-mining score:
\begin{equation}
  s_m^{\mathrm{FDR}}(x)
  =
  (1-\alpha)s_m^{\mathrm{key}}(x)
  +
  \alpha s_m^{\mathrm{dom}}(x),
\end{equation}
where $\alpha$ controls the contribution of feature-domain memory. In the equations below, the superscript $\mathrm{FDR}$ denotes the FDR-Prompt routing module.
This score is used for both Top-$K$ prompt selection and soft prompt
fusion. Let
\begin{equation}
  d_m^{\mathrm{FDR}}(x)=1-s_m^{\mathrm{FDR}}(x)
\end{equation}
be the unified prompt distance. For the selected prompt set
$\mathcal{S}_{\mathrm{FDR}}(x)$, the fused prompt at layer $\ell$ is
\begin{equation}
  \bar P_\ell^{\mathrm{FDR}}(x)
  =
  \sum_{m\in\mathcal{S}_{\mathrm{FDR}}(x)}
  \omega_m^{\mathrm{FDR}}(x)P_{\ell,m},
\end{equation}
where
\begin{equation}
  \omega_m^{\mathrm{FDR}}(x)
  =
  \frac{
  \exp(-d_m^{\mathrm{FDR}}(x)/\tau_p)
  }{
  \sum_{j\in\mathcal{S}_{\mathrm{FDR}}(x)}
  \exp(-d_j^{\mathrm{FDR}}(x)/\tau_p)
  } .
\end{equation}

The fused prompt conditions the frozen backbone and produces the
prompt-conditioned feature
\begin{equation}
  h(x)=F_\theta
  \left(x;\{\bar P_\ell^{\mathrm{FDR}}(x)\}_{\ell}\right).
\end{equation}
The corresponding logits are
\begin{equation}
  o_y(x)=w_y^\top h(x).
\end{equation}

The training objective for the prompt-mining stage is
\begin{equation}
  \mathcal{L}_{\mathrm{prompt}}
  =
  \mathcal{L}_{\mathrm{ce}}(o(x),y)
  +
  \lambda_p
  \frac{1}{K}
  \sum_{m\in\mathcal{S}_{\mathrm{FDR}}(x)}
  d_m^{\mathrm{FDR}}(x).
\end{equation}

When $\alpha=0$, the model becomes the key-only prompt-mining
variant used as the matched baseline. The proposed FDR-Prompt module
uses both prompt-key compatibility and feature-domain evidence. It
does not train a separate domain classifier and does not require a
hard test-time domain label. Instead, it produces sample-adaptive
prompt indices and fusion weights, so different images can reuse
different mixtures of historical prompt knowledge.

In the unified pipeline, FDR-Prompt targets the first consolidation
stage by reducing prompt-mining drift.

\begin{table*}[!t]
\centering
\scriptsize
\resizebox{\linewidth}{!}{
\begin{tabular}{lccccc}
\toprule
\textbf{Method} & \textbf{DomainNet} & \textbf{ImageNet-R} & \textbf{ImageNet-C} & \textbf{ImageNet-Mix} & \textbf{Average}\\
\midrule
L2P~\cite{wang2022learning} & $53.74{\pm}0.04$ & $56.55{\pm}0.33$ & $77.86{\pm}0.44$ & $64.20{\pm}0.34$ & $63.09{\pm}0.16$\\
S-Prompts~\cite{wang2022sprompts} & $44.08{\pm}0.05$ & $27.23{\pm}0.16$ & $60.25{\pm}0.28$ & $24.25{\pm}0.19$ & $38.95{\pm}0.09$\\
DualPrompt~\cite{wang2022dualprompt} & $55.18{\pm}0.02$ & $59.47{\pm}1.00$ & $78.52{\pm}0.30$ & $63.57{\pm}0.17$ & $64.19{\pm}0.26$\\
ESN~\cite{wang2023isolation} & $45.74{\pm}0.25$ & $16.39{\pm}0.23$ & $68.34{\pm}0.39$ & $14.99{\pm}0.53$ & $36.37{\pm}0.19$\\
CODA-Prompt~\cite{smith2023coda} & $55.81{\pm}0.03$ & $55.21{\pm}0.33$ & $78.25{\pm}0.16$ & $64.92{\pm}0.04$ & $63.55{\pm}0.09$\\
InfLoRA~\cite{liang2024inflora} & $48.76{\pm}0.30$ & $41.20{\pm}1.65$ & $53.12{\pm}0.16$ & $35.38{\pm}0.27$ & $44.62{\pm}0.43$\\
Cprompt~\cite{gao2024consistent} & $52.88{\pm}0.12$ & $59.48{\pm}1.09$ & $70.08{\pm}0.07$ & $63.64{\pm}0.74$ & $61.52{\pm}0.33$\\
C-Prompt~\cite{liu2024compositional} & $58.66{\pm}0.05$ & $62.43{\pm}0.49$ & $79.84{\pm}0.38$ & $65.35{\pm}0.52$ & $66.57{\pm}0.20$\\
DualCP~\cite{wang2025dualcp} & $60.13{\pm}0.00$ & $63.20{\pm}0.30$ & $81.10{\pm}0.34$ & $66.80{\pm}0.29$ & $67.81{\pm}0.18$\\
KA-prompt~\cite{xu2025componential} & $62.91{\pm}0.14$ & $66.51{\pm}0.36$ & $85.43{\pm}0.56$ & $70.35{\pm}0.32$ & $71.30{\pm}0.19$\\
\midrule
\textbf{Ours} & $\mathbf{64.68{\pm}0.03}$ & $\mathbf{75.13{\pm}0.09}$ & $\mathbf{86.69{\pm}0.47}$ & $\mathbf{71.83{\pm}0.24}$ & $\mathbf{74.58{\pm}0.21}$\\
\bottomrule
\end{tabular}}
\caption{The Avg-ACC performance comparison across four DIL benchmarks.}
\label{tab:official_landscape}
\end{table*}

\subsubsection{TAFM: Task-Adaptive Feature Modulation}

FDR-Prompt determines which reusable prompt knowledge enters the
backbone, but it does not guarantee that the resulting
prompt-conditioned feature is fully aligned across domains. We
therefore introduce TAFM, a lightweight feature modulation function:

% FDR addresses prompt reuse, but it does not guarantee that the resulting prompt-conditioned feature is fully aligned across domains. We therefore introduce TAFM, a lightweight feature modulation function:
\begin{equation}
  \tilde h = h + \rho\,\Delta_\phi(h),
\end{equation}
where $h$ is the prompt-conditioned class-token feature, $\Delta_\phi$ is a lightweight affine feature modulator, and $\rho$ controls modulation scale. The modulator predicts a bounded scale-shift pair $(\gamma,\beta)$, giving
\begin{equation}
  \tilde h
  =
  h + \rho\left(\tanh(\gamma)\odot h+\beta\right).
\end{equation}
The main variant uses no test-time domain statistics; it learns a sample-conditioned correction from $h$ itself and is applied immediately before the classifier head. In the unified pipeline, TAFM reduces \emph{representation-stage drift} after prompted forwarding.

\subsubsection{DUCT: Dual-Anchor Unified Classifier Tuning}

Classifier consolidation is motivated by the third term in the decomposition. We reserve $\theta$ for the frozen visual backbone and use $W$ for the classifier. Let $W=\{w_y\}_{y\in\mathcal{Y}}$ be the current classifier after minibatch updates on the current domain. Such a fresh classifier can adapt to the current domain but drift away from old-domain decision geometry. DUCT therefore stores two compact anchors after each domain: a historical classifier anchor $W^\star=\{w_y^\star\}$ copied from the classifier weights after session training, and a visual prototype anchor $\bar P=\{\bar p_y\}$ accumulated from normalized prompt-conditioned features.

During later sessions, DUCT regularizes the current classifier toward both anchors when they are available:
\begin{align}
  \mathcal{L}_{\mathrm{cls}}
  &=
  \frac{1}{|\mathcal{A}|}
  \sum_{y\in\mathcal{A}}
  \left(1-\cos(w_y,w_y^\star)\right) \nonumber\\
  &\quad+
  \lambda_{\mathrm{proto}}
  \frac{1}{|\mathcal{B}|}
  \sum_{y\in\mathcal{B}}
  \left(1-\cos(w_y,\bar p_y)\right).
\end{align}
where $\mathcal{A}$ is the set of classes with a saved classifier anchor, $\mathcal{B}$ is the set of classes with a visual prototype, and $\lambda_{\mathrm{proto}}$ corresponds to \texttt{duct\_cls\_proto\_weight}. The classifier anchor is updated only after a domain finishes, while the loss is applied during subsequent minibatch training. Conceptually, $W$ is the fresh current classifier and $W^\star$ is the historical smoothed/consolidated classifier state used to retain old-domain knowledge.

The full objective during a session is
\begin{equation}
  \mathcal{L}
  =
  \mathcal{L}_{\mathrm{prompt}}
  + \lambda_{\mathrm{cls}}\mathcal{L}_{\mathrm{cls}}
\end{equation}

% \begin{equation}
%   \mathcal{L}
%   =
%   \mathcal{L}_{\mathrm{base}}
%   + \lambda_{\mathrm{cls}}\mathcal{L}_{\mathrm{cls}}
% \end{equation}
where $\lambda_{\mathrm{cls}}$ controls classifier consolidation.

The stored anchors are compact tensors rather than replay images. At the end of a session, the implementation updates visual prototypes by EMA over classwise prompt-conditioned features and copies the current classifier weight matrix into the classifier-anchor buffer. This makes classifier consolidation a training-time regularizer, not a test-label calibration trick. In the unified pipeline, DUCT is responsible for the third consolidation target: reducing \emph{classifier-stage drift}.

The output of FDR-Prompt is the input to TAFM, and the output of TAFM
is interpreted by the classifier consolidated by DUCT. Their
roles are sequential: FDR-Prompt determines which reusable knowledge
enters the backbone, TAFM determines how that knowledge is represented,
and DUCT determines how the representation is converted into class
evidence. A detailed conceptual comparison with prompt-only DIL is
provided in the appendix.
% The output of FDR is the input to TAFM, and the output of TAFM is interpreted by the classifier consolidated by DUCT. Their roles are sequential: prompt composition determines which knowledge enters the backbone, feature modulation determines how that knowledge is represented, and classifier consolidation determines how the representation is converted into class evidence. A detailed conceptual comparison with a prompt-only DIL view is provided in the appendix.

The ablations follow the same sequence. Each component is evaluated at its intended intervention point, and the complete system tests whether the three corrections remain complementary when composed.

\begin{table*}[!t]
\centering
\scriptsize
\resizebox{\textwidth}{!}{
\begin{tabular}{lccccccc}
\toprule
\textbf{Method} & \textbf{Real} & \textbf{Quickdraw} & \textbf{Painting} & \textbf{Sketch} & \textbf{Infograph} & \textbf{Clipart} & \textbf{Avg-ACC}\\
\midrule
% EWC~\cite{kirkpatrick2017overcoming} & $60.57{\pm}0.56$ & $25.43{\pm}1.5$ & $44.55{\pm}1.16$ & $50.06{\pm}0.18$ & $25.69{\pm}0.56$ & $76.29{\pm}0.37$ & $47.10{\pm}0.58$\\
% LwF~\cite{li2018learning} & $68.52{\pm}0.05$ & $33.10{\pm}0.45$ & $54.80{\pm}0.32$ & $58.54{\pm}0.31$ & $35.45{\pm}0.60$ & $78.67{\pm}0.20$ & $54.85{\pm}0.06$\\
L2P~\cite{wang2022learning} & $77.96{\pm}0.12$ & $19.09{\pm}0.11$ & $59.75{\pm}0.17$ & $56.38{\pm}0.04$ & $30.52{\pm}0.13$ & $78.74{\pm}0.06$ & $53.74{\pm}0.43$\\
S-Prompts~\cite{wang2022sprompts} & $65.54{\pm}0.08$ & $8.42{\pm}0.38$ & $47.24{\pm}0.12$ & $43.96{\pm}0.03$ & $20.99{\pm}0.02$ & $78.35{\pm}0.09$ & $44.08{\pm}0.05$\\
DualPrompt~\cite{wang2022dualprompt} & $78.11{\pm}0.01$ & $24.36{\pm}0.12$ & $60.67{\pm}0.11$ & $57.85{\pm}0.14$ & $30.88{\pm}0.07$ & $79.23{\pm}0.11$ & $55.18{\pm}0.02$\\
ESN~\cite{wang2023isolation} & $65.95{\pm}0.11$ & $9.87{\pm}0.39$ & $48.29{\pm}0.49$ & $48.93{\pm}0.56$ & $22.17{\pm}0.27$ & $79.24{\pm}0.13$ & $45.74{\pm}0.25$\\
CODA-Prompt~\cite{smith2023coda} & $78.37{\pm}0.03$ & $23.89{\pm}0.03$ & $60.33{\pm}0.03$ & $59.98{\pm}0.07$ & $31.82{\pm}0.01$ & $\mathbf{80.46{\pm}0.08}$ & $55.81{\pm}0.03$\\
InfLoRA~\cite{liang2024inflora} & $66.36{\pm}0.32$ & $18.54{\pm}0.64$ & $49.17{\pm}0.25$ & $52.47{\pm}0.27$ & $26.18{\pm}0.25$ & $\underline{79.83{\pm}0.24}$ & $48.76{\pm}0.30$\\
Cprompt~\cite{gao2024consistent} & $\mathbf{83.47{\pm}0.08}$ & $26.24{\pm}0.46$ & $67.30{\pm}0.26$ & $45.78{\pm}0.29$ & $28.90{\pm}0.16$ & $65.58{\pm}0.19$ & $52.88{\pm}0.12$\\
C-Prompt~\cite{liu2024compositional} & $\underline{83.34{\pm}0.11}$ & $\underline{49.17{\pm}0.30}$ & $64.55{\pm}0.23$ & $57.20{\pm}0.22$ & $\underline{32.29{\pm}0.10}$ & $65.44{\pm}0.06$ & $58.66{\pm}0.05$\\
DualCP~\cite{wang2025dualcp} & $80.52{\pm}0.00$ & $42.61{\pm}0.00$ & $65.40{\pm}0.00$ & $60.15{\pm}0.00$ & $35.72{\pm}0.00$ & $76.38{\pm}0.00$ & $60.13{\pm}0.00$\\
KA-Prompt~\cite{xu2025componential} & $82.30{\pm}0.07$ & $\mathbf{52.12{\pm}0.26}$ & $\underline{68.42{\pm}0.15}$ & $\underline{62.43{\pm}0.23}$ & $\underline{38.25{\pm}0.16}$ & $72.97{\pm}0.38$ & $\underline{62.91{\pm}0.14}$\\

\midrule
\textbf{Ours} & $82.89{\pm}0.03$ & $46.48{\pm}0.19$ & $\mathbf{70.06{\pm}0.16}$ & $\mathbf{68.81{\pm}0.15}$ & $\mathbf{42.67{\pm}0.23}$ & $77.16{\pm}0.14$ & $\mathbf{64.68{\pm}0.03}$\\
\bottomrule

\end{tabular}}
\caption{The per-domain performance comparison on DomainNet.}
\label{tab:domainnet_per_domain_context}
\end{table*}

\section{Experiments}

\subsection{Experimental Settings}

All main experiments use a matched implementation, identical preprocessing, and the same prompt-pool configuration. Results that support a main claim are averaged over seeds $3407$, $42$, and $2024$. Older previous runs are not mixed with this protocol.

We evaluate our framework on four domain-incremental benchmarks: \domainnet{}, \imagenetr{}, ImageNet-C, and ImageNet-Mix. \domainnet{} contains six domains (Real, Quickdraw, Painting, Sketch, Infograph, and Clipart) over 345 classes, while \imagenetr{} contains 15 visual-style domains with a shared 200-class label space. ImageNet-C and ImageNet-Mix follow their respective domain-incremental protocols, with their construction and domain definitions detailed in the appendix.We report final \avgacc{}, final average forgetting, per-domain accuracy, and old-domain retention where applicable. Additional implementation details and run traces are provided in the appendix.

\subsection{Comparison with Existing Methods}

Table~\ref{tab:official_landscape} summarizes the published baseline landscape under the original DIL protocol. It establishes the strength of prompt-based competitors and the relative difficulty of the commonly used benchmarks. Because backbone implementation and preprocessing affect absolute accuracy, these published values are treated as external context; all quantitative claims about our modules use the matched comparisons below.

Table~\ref{tab:domainnet_per_domain_context} gives the per-domain DomainNet comparison. Under the matched DomainNet runs recovered from the server, the FDR-Prompt line improves the final average over the matched prompt baseline, although the row should be read as protocol-aware evidence rather than a direct external leaderboard replacement.

\begin{table}[!t]
\centering
\scriptsize
\makebox[\linewidth][c]{%
\setlength{\tabcolsep}{12pt}
\begin{tabular}{lcc}
\toprule

\textbf{Method} & \textbf{Avg-ACC} & \textbf{Final forgetting}\\
\midrule
Key-only prompt mining & $70.76{\pm}0.22$ & $2.87{\pm}0.31$\\
FDR-Prompt & $71.81{\pm}0.74$ & $3.18{\pm}0.42$\\
FDR-Prompt+TAFM & $73.99{\pm}0.49$ & $2.21{\pm}0.34$\\
FDR-Prompt+DUCT & $73.72{\pm}0.24$ & $2.45{\pm}0.55$\\
\textbf{Ours} & $\mathbf{75.13{\pm}0.09}$ & $\mathbf{1.83{\pm}0.25}$\\

% \textbf{Method} & \textbf{Avg-ACC} & \textbf{Final forgetting}\\
% \midrule
% Base & $70.76{\pm}0.22$ & $2.87{\pm}0.31$\\
% FDR & $71.81{\pm}0.74$ & $3.18{\pm}0.42$\\
% FDR+TAFM & $73.99{\pm}0.49$ & $2.21{\pm}0.34$\\
% FDR+DUCT & $73.72{\pm}0.24$ & $2.45{\pm}0.55$\\
% \textbf{Full} & $\mathbf{75.13{\pm}0.09}$ & $\mathbf{1.83{\pm}0.25}$\\
\bottomrule
\end{tabular}
}
\caption{Ablation results on ImageNet-R. \textbf{Bold} indicates the best result.}
\label{tab:forgetting}
\end{table}

\subsection{Main Results and Ablation Studies}

The complete matched \imagenetr{} results are reported in the
appendix. The key-only prompt-mining baseline obtains
$70.75{\pm}0.22$ \avgacc{}. Activating the complete FDR-Prompt module
raises performance to $71.81{\pm}0.74$, a gain of $1.06$ points. Adding
TAFM to FDR-Prompt reaches $73.99{\pm}0.49$, while adding DUCT
reaches $73.72{\pm}0.24$. The complete framework obtains
$75.13{\pm}0.09$, improving over the key-only prompt-mining baseline
by $4.38$ points and over FDR-Prompt alone by $3.32$ points.
% The complete matched \imagenetr{} results are reported in the appendix. The base prompt learner obtains $70.75{\pm}0.22$ \avgacc{}. Adding FDR raises performance to $71.81{\pm}0.74$, a gain of $1.06$ points. On top of FDR, TAFM reaches $73.99{\pm}0.49$, while DUCT reaches $73.72{\pm}0.24$. The complete framework obtains $75.13{\pm}0.09$, improving the base learner by $4.38$ points and FDR by $3.32$ points.

The ablations follow the proposed decomposition: FDR-Prompt improves prompt reuse, while TAFM and DUCT independently reduce residual representation and classifier drift. Their combination yields additional gains over either pair, confirming complementary rather than interchangeable corrections.
% The component results follow the proposed error decomposition. FDR improves prompt reuse but leaves feature and classifier drift untreated. TAFM and DUCT independently improve FDR, indicating that each downstream stage contributes residual error. Their combination gives a further gain of $1.14$ points over FDR+TAFM and $1.41$ points over FDR+DUCT, showing that representation correction and classifier consolidation are complementary rather than interchangeable.

The appendix further isolates the internal design of FDR-Prompt. The
analysis shows that feature-domain similarity should act as a soft
prompt-use prior inside the unified prompt-mining module rather than
as an isolated hard reranking cue.
% The appendix further isolates the internal FDR design. That analysis shows that feature-domain similarity should be used as a soft prompt-use prior rather than as an isolated hard reranking cue.

\begin{figure}[t]
\centering
\includegraphics[width=\columnwidth]{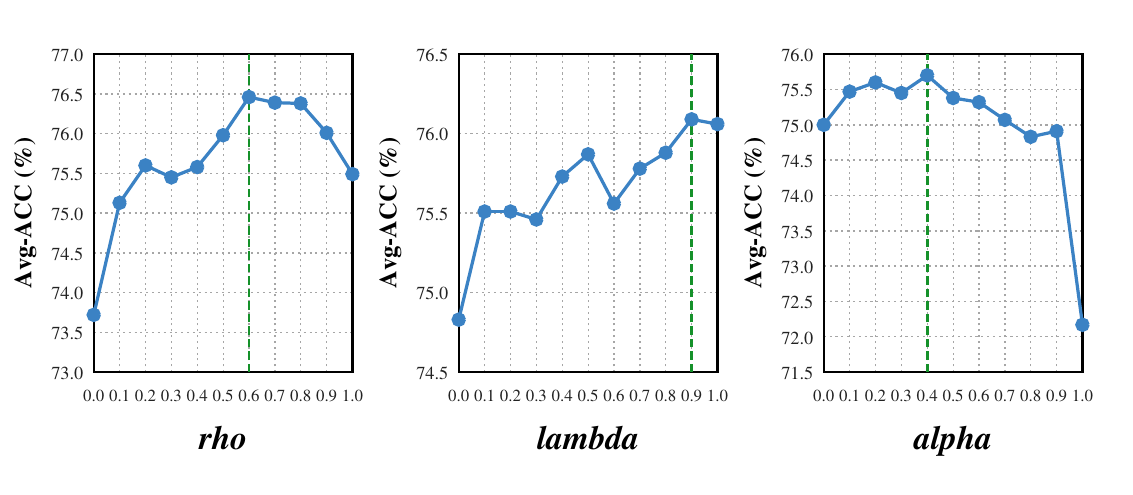}
\caption{Ablation studies on the hyper-parameters under ImageNet-R dataset.}
\label{fig:sensitivity_screen}
\end{figure}

\begin{figure}[!htbp]
\centering
\includegraphics[width=1\columnwidth]{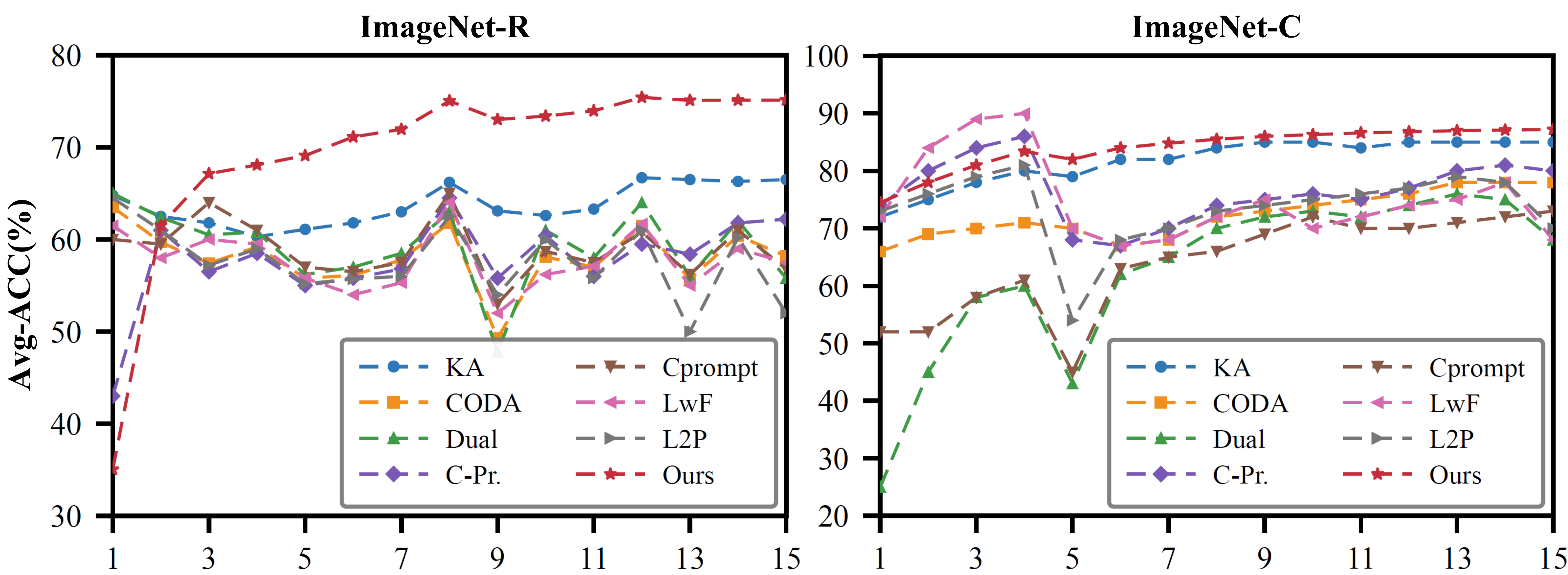}
\caption{The seen domain performance tendency along domain incremental learning process.}
\label{fig:seen_domain_trend}
\end{figure}

\paragraph{Per-domain behavior.}
Figure~\ref{fig:seen_domain_trend} visualizes the average accuracy over domains that have already appeared in the incremental stream. The ImageNet-R trajectory is computed from the matched per-session result files by averaging the accuracies of domains $1,\ldots,t$ at each session $t$. The ImageNet-C panel is retained as a protocol reference, while the final per-domain delta plot is moved to the appendix.

\section{Hyperparameter Sensitivity Screen}

We additionally run a three-seed sensitivity screen on ImageNet-R to assess brittleness and identify boundary conditions. Each sweep changes one hyperparameter while keeping the remaining full-method configuration fixed; the trends are summarized in Figure~\ref{fig:sensitivity_screen}.

% \begin{figure*}[t]
% \centering
% \begin{minipage}[t]{0.49\textwidth}
% \centering
% \includegraphics[width=\linewidth]{figure_table_sources/ordered_by_paper/main/M08_Figure2_seen_domain_trend/figure_imagenet_r.pdf}
% \end{minipage}
% \hfill
% \begin{minipage}[t]{0.49\textwidth}
% \centering
% \includegraphics[width=\linewidth]{figure_table_sources/ordered_by_paper/main/M08_Figure2_seen_domain_trend/figure_imagenet_c.pdf}
% \end{minipage}
% \caption{The seen domain performance tendency along domain incremental learning process.}
% \label{fig:seen_domain_trend}
% \end{figure*}

% \begin{figure}[t]
% \centering
% \begin{minipage}[t]{0.23\textwidth}
% \centering
% \includegraphics[width=\linewidth]{figure_table_sources/ordered_by_paper/main/M08_Figure2_seen_domain_trend/figure_imagenet_r.pdf}
% \end{minipage}
% \hfill
% \begin{minipage}[t]{0.23\textwidth}
% \centering
% \includegraphics[width=\linewidth]{figure_table_sources/ordered_by_paper/main/M08_Figure2_seen_domain_trend/figure_imagenet_c.pdf}
% \end{minipage}
% \caption{The seen domain performance tendency along domain incremental learning process.}
% \label{fig:seen_domain_trend}
% \end{figure}

The completed screen gives three useful observations. First, TAFM has a broad effective regime: removing it ($\rho=0$) reduces accuracy to $73.72{\pm}0.20$, while moderate-to-large scales remain strong and $\rho=0.6$ reaches $76.46{\pm}0.36$. Second, DUCT is beneficial but not monotonic; the best screened value is $\lambda_{\mathrm{cls}}=0.9$ with $76.09{\pm}0.18$, while $\lambda_{\mathrm{cls}}=0$ drops to $74.83{\pm}0.42$. Third, the FDR-Prompt routing mixture has an important boundary condition: in the fully consolidated system, $\alpha=0.0$ obtains the best screened mean ($76.00{\pm}0.29$), while over-weighting the feature-domain cue hurts and $\alpha=1.0$ drops to $72.17{\pm}0.62$.

This finding does not imply that FDR-Prompt is ineffective: it remains
useful in the main ablation, where it improves over key-only prompt
mining. The sensitivity screen instead shows that feature-domain
memory should act as a weak prior once TAFM and DUCT are active, since
excessive weighting can over-correct prompt-key evidence. Thus, its
contribution should remain conservative in the fully consolidated
pipeline.
% This finding should not be interpreted as evidence that FDR-Prompt is
% ineffective. FDR-Prompt remains useful in the main ablation, where the
% unified prompt-mining module improves over key-only prompt mining.
% Rather, the sensitivity screen shows that the feature-domain center
% should act as a weak internal prior once TAFM and DUCT are active.
% In the full system, TAFM and DUCT already reduce feature mismatch
% and classifier drift, so an excessively large domain-center weight can
% over-correct prompt-key evidence. We therefore report this as a
% boundary condition: feature-domain memory is useful inside the
% prompt-mining module, but its contribution should remain conservative
% in the fully consolidated pipeline.
% This last finding should not be read as saying that FDR is useless. FDR remains independently useful in the main ablation, where FDR-only improves over Ours (base). Rather, the sensitivity screen shows that the feature-domain center should be treated as a weak auxiliary prior once TAFM and DUCT are active. In the full system, TAFM and DUCT already reduce feature mismatch and classifier drift, so a strong domain-center term can over-correct prompt-key retrieval. We therefore keep the main paper's original method line unchanged and report this as a boundary condition: FDR is useful as prompt-stage consolidation, but its routing weight should be conservative in a fully consolidated pipeline.

\takeaway{The dense screen provides robustness evidence and exposes a
boundary condition of FDR-Prompt: feature-domain memory improves
prompt mining as an internal cue, but it should remain a weak prior
rather than dominate prompt-key evidence in the full
TAFM+DUCT system.}
% \takeaway{The dense screen is useful as robustness evidence and as a future tuning guide. It also reveals a limitation of FDR: feature-domain routing is beneficial as an independent cue, but in the full TAFM+DUCT system it should behave as a weak prior rather than dominate prompt retrieval.}

\subsection{Forgetting and Retention Analysis}

Because DIL is ultimately a forgetting problem, final \avgacc{} alone is not sufficient. We therefore compute final average forgetting from the archived per-session result files. For domain/task $j$, let $a_{t,j}$ be the accuracy on $j$ after session $t$. The final forgetting score is
\begin{equation}
\mathcal{F}
=\frac{1}{T-1}\sum_{j=1}^{T-1}
\left(
\max_{t\in\{j,\ldots,T\}} a_{t,j}
-a_{T,j}
\right).
\end{equation}
Lower values indicate better retention of previously learned domains.

\begin{figure}[!htbp]
\centering
\includegraphics[width=0.98\columnwidth]{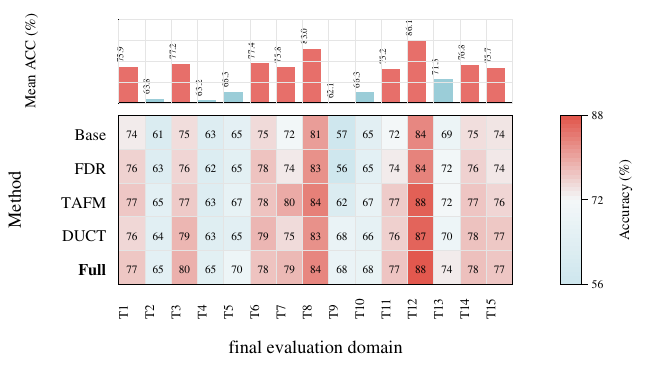}
\caption{Final per-domain accuracy on ImageNet-R.}
\label{fig:final_accuracy_heatmap}
\end{figure}

Table~\ref{tab:forgetting} shows that the complete framework obtains both the highest final accuracy and the lowest final forgetting. FDR-Prompt alone improves \avgacc{} but increases forgetting from $2.87$ to $3.18$, revealing that better prompt reuse does not by itself preserve old-domain decisions. TAFM reduces forgetting to $2.21$, DUCT to $2.45$, and their combination to $1.83$. Figure~\ref{fig:final_accuracy_heatmap} verifies that the final gain is broadly distributed across domains rather than caused by one favorable domain. The old-domain retention curve is provided in the appendix.

\subsection{Mechanism Analysis}

We next check whether the proposed modules change the quantities they are designed to affect. These diagnostics are computed from saved training states: class/domain prototype sums, squared sums, and EMA classifier weights. They do not use test labels or external data.

Table~\ref{tab:mechanism_diagnostics} evaluates the quantities targeted by TAFM and DUCT. TAFM increases class separation relative to FDR-Prompt, while its effect on compactness varies with state and dataset, suggesting that its gain comes from reshaping discriminative geometry rather than uniformly shrinking features. DUCT changes decision geometry directly: the mean classifier-prototype cosine rises from $0.019{\pm}0.016$ for FDR-Prompt to $0.175{\pm}0.013$ for FDR-Prompt+DUCT and $0.279{\pm}0.005$ for the complete framework, linking this improvement to classifier consolidation.

\begin{table}[!t]
\centering
\scriptsize
\begin{tabular}{lcccc}
\toprule
\textbf{Method}
& \textbf{CC}
& \textbf{DC}
& \textbf{CS}
& \textbf{CPC} \\
\midrule
FDR-Prompt
& $0.63$
& $0.47$
& $0.63$
& $0.02$ \\

FDR-Prompt+TAFM
& $0.67$
& $0.51$
& $0.68$
& $0.24$ \\

FDR-Prompt+DUCT
& $0.65$
& $0.44$
& $0.66$
& $0.18$ \\
\textbf{Ours}
& $0.66$
& $0.55$
& $0.69$
& $0.28$ \\
\bottomrule
\end{tabular}
\caption{Mechanism diagnostics on ImageNet-R. 
CC denotes Class Compactness, DC denotes Domain Compactness, 
CS denotes Class Separation, and CPC denotes Cls-prototype Cosine. 
Values are mean over three seeds.}
\label{tab:mechanism_diagnostics}
\end{table}

\section{Conclusion}

This paper identifies cascaded drift across prompt routing, prompt-conditioned representation, and classifier geometry in prompt-based domain-incremental learning. To address this issue, we propose a multi-level drift consolidation framework that integrates FDR-Prompt, TAFM, and DUCT to progressively improve prompt reuse, feature representation, and classifier stability. Experiments on four domain-incremental benchmarks demonstrate consistent improvements in recognition accuracy and knowledge retention. In particular, the proposed method achieves 75.13\% Avg-ACC on ImageNet-R, outperforming the matched key-only prompt-mining baseline by 4.38 percentage points while reducing final forgetting from 2.87 to 1.83. These results confirm the effectiveness of jointly consolidating the prompt, feature, and classifier levels.
% We identified cascaded drift across reusable prompt mining,
% prompt-conditioned representation, and classifier geometry in
% prompt-based DIL. \method{} addresses these stages with FDR-Prompt,
% task-adaptive feature modulation, and classifier consolidation.
% FDR-Prompt unifies prompt-key compatibility and feature-domain memory
% into a single feature-guided prompt-mining process. The complete
% framework improves ImageNet-R \avgacc{} from $70.75{\pm}0.22$ to
% $75.13{\pm}0.09$ while reducing final forgetting. Experiments across DomainNet, ImageNet-C, and ImageNet-Mix further assess the cross-dataset robustness of the proposed framework. The results show that
% reusable prompt knowledge is most effective when prompt use,
% representation formation, and decision geometry are consolidated
% jointly.
% We identified cascaded drift across prompt retrieval, prompt-conditioned representation, and classifier geometry in prompt-based DIL. \method{} addresses these stages with feature-domain routed prompting, task-adaptive feature modulation, and classifier consolidation. The complete framework improves ImageNet-R \avgacc{} from $70.75{\pm}0.22$ to $75.13{\pm}0.09$ while reducing final forgetting, and it remains above the matched prompt baseline on DomainNet. The results show that preserving prompt knowledge is most effective when the representation and decision geometry that consume that knowledge are consolidated as well.

\bibliography{fdr_prompt_tafm_duct}

\end{document}